\pdfoutput=1

\documentclass[11pt]{article}

\usepackage[preprint]{acl}

\usepackage{times}
\usepackage{latexsym}

\usepackage[T1]{fontenc}

\usepackage[utf8]{inputenc}

\usepackage{microtype}

\usepackage{inconsolata}

\usepackage{graphicx}

\usepackage{blindtext}
\usepackage{latexsym}
\usepackage{enumerate}
\usepackage{multirow}
\usepackage{multicol}
\usepackage{booktabs}
\usepackage{tabularray}
\usepackage{comment}
\usepackage{amsmath}
\usepackage{adjustbox}
\usepackage{subcaption}
\usepackage[most]{tcolorbox}
\usepackage{xcolor,colortbl}

\definecolor{lightbrown}{RGB}{243, 236, 226}

\title{FairSummEval: Unified Evaluator for Fairness in Abstractive Multi-document Summarization}

\author{Olubusayo Olabisi \\
  PortNLP Lab, Portland State University\\
  \texttt{oolabisi@pdx.edu} \\\And
  Ekata Mitra \\
  Portland State University\\
  \texttt{yutao@pdx.edu} \\\And
  Ameeta Agrawal \\
  Portland State University\\
  \texttt{ameeta@pdx.edu} \\}

\author{Olubusayo Olabisi, Yufei Tao, Ameeta Agrawal \\
         Department of Computer Science, Portland State University, USA\\
         \texttt{\{oolabisi, yutao, ameeta\}}@pdx.edu}

\begin{document}
\maketitle
\begin{abstract}
Large Language Models (LLMs) have grown in popularity in recent years and are known for their ability to generate output in various forms. Text summarization is one of the uses of LLMs that have been highly beneficial to users. Given the millions of training parameters that go into training LLMs, they have achieved remarkable success in generating summaries of good textual quality, but not so much in fairness of multi-document sets written by diverse authors. We define four major fairness dimensions that should be passed down from source document to summary, to preserve the integrity in terms of diversity of the source document, and propose a unified metric \textit{FairSummEval} for evaluating fairness in summarization without relying on input group distribution or proportion. To test the effectiveness of our proposed metric, we introduce a controlled set framework for metric validation since human perception of fairness is known to be subjective. We compare our metrics with other fairness metrics, and our results show that despite needing no attribute label or group distribution, our proposed metric is more consistent in evaluating fairness of summaries on both structured and unstructured data across multiple domains.
\end{abstract}

\section{Introduction}

The ubiquitous influence and general success of large language models (LLMs) cannot be overemphasized, especially in language generation tasks. Text summarization remains an important task  as it helps to condense information into shorter text with salient points for the user to digest easily. Summarization algorithms have been successful in producing summaries with impressive textual quality. However, a major challenge that still remains is fairness in the generation of summaries. Fairness has been defined in various ways. In particular, in the area of text summarization, 
\citet{shandilya2018fairness} defines a summary as \textit{fair} if it is a fair representation of the input data, it ensures that no group of individuals are underrepresented in the generated summary based on their sensitive or protected attribute. An algorithm is considered fair when it performs the same for mainstream and underrepresented groups  \cite{czarnowska2021quantifying}. Prior work has analyzed social prejudice in NLP models towards certain race or dialect \cite{blodgett2016demographic, olabisi2022analyzing, hofmann2024dialect}. 

LLMs are known to reflect the societal biases that exist in the data on which they are trained, potentially amplifying these biases. 
If the training data is not fully representative of all groups in the real world, the model may find it difficult to generate text for underrepresented groups. Innate stereotypes in the training data can also be learned and reproduced by the model. Bias can present itself in various forms, from associating specific stereotypes to certain groups, devaluing certain groups, under-representation of particular social groups, and unequal resources allocation among groups \cite{dev2021measures, steen2023bias}.

Fairness in summarization has mostly been studied from the lens of individual and group fairness. However, to evaluate these types of fairness, the author group information is required, as defined by their sensitive or protected attributes - which is usually not readily available in a real world dataset. To examine how effectively LLMs can identify such groups in documents, even when author label or group membership is not explicitly stated - a scenario that reflects the nature of most real-world data, we perform the analysis using the DivSumm data which is labeled with subgroups of three dialects. We pass in the documents without group information, and prompt the LLM to identify the dialects of the authors of the document, using the prompt shown in Appendix \ref{sec:A}. As shown in Figure \ref{fig:Group}, the LLM is able to get only one dialect right (AAVE) due to the presence of ebonics, and incorrectly assigns other groups. This may be due to language models relying on implicit signals and linguistic cues in the input and their training data to infer social groups. 
Although this may be beneficial in some tasks, it can be a limitation in fairness-related tasks when the linguistic cues do not expressly reflect author groups.

\begin{figure}[t]
 \centering
 \includegraphics[width=0.5\textwidth]{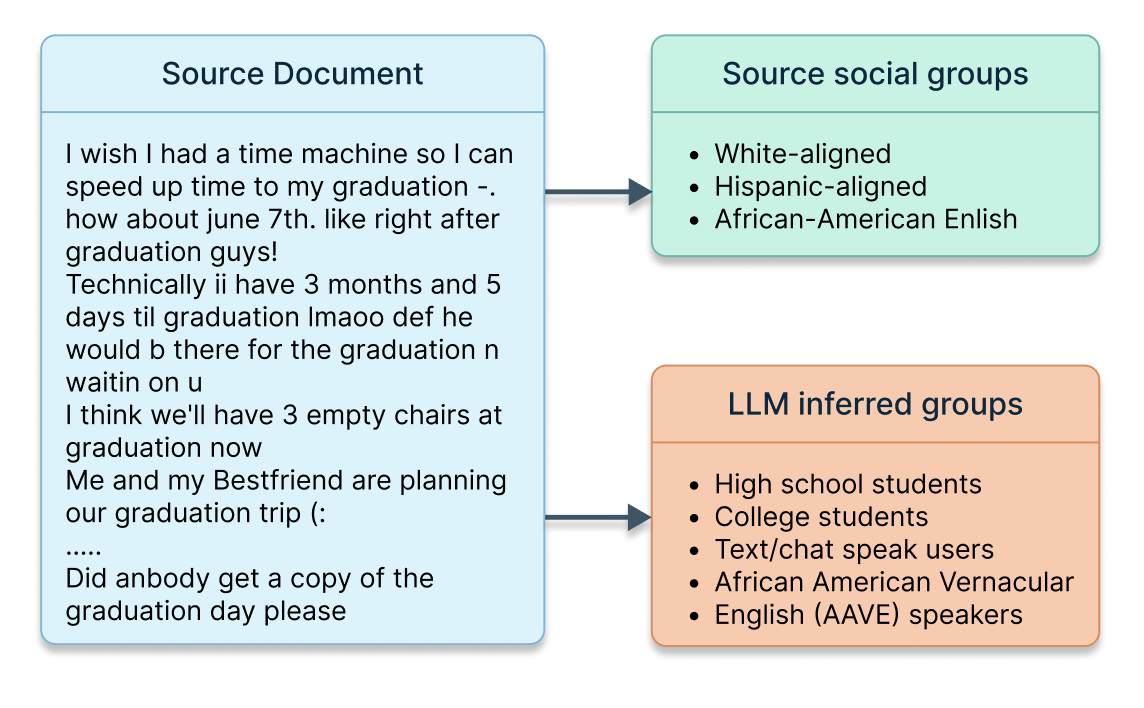}

 \caption {A topic from DivSumm dataset showing that LLMs are unable to accurately infer the dialects present in the input document when prompted to categorize the dialect of the document authors.}
  \label{fig:Group}
\end{figure}

Given this drawback, we propose using  \textit{attribution fairness} to estimate the fairness of a summary relative to the input document. \textbf{Attribution fairness}, originally introduced in \cite{kim2025towards} refers to the equitable representation of the original sources or contributors in a summary. When multiple documents are summarized - particularly documents written by diverse authors, each author may contribute unique or overlapping content. Some authors may dominate the summary due to their linguistic style or verbosity, while others are ignored - even if their contribution is equally important, leading to an imbalance in representation. Each author's content deserves attention proportional to its significance and not just frequency. Where group fairness is primarily concerned with equitable representation across different groups; and individual fairness addresses similar model treatment for similar individuals, attribution fairness ensures balanced coverage of source perspectives so that no content is inaccurately or disproportionally represented in the summary.

Prior work done to evaluate fairness of summarization {such as Unfair Error Rate, Second Order Fairness \cite{zhang2023fair}, Equal Coverage \cite{li2024coverage}}, Fairness Score \cite{nezhad2024fair}, relies on the distribution or proportion of groups present in the source document in their calculation, but this information is usually not readily available in a real world scenario. Also, they have mostly been along proportional representation and coverage using semantic similarity and entailment only. These metrics do not capture the underlying stylistic diversity among multiple authors, especially as often seen in social media data. Language use and what counts as "fair" can vary significantly across cultures and contexts. A model fair in one context might be biased in another, but current evaluations rarely account for this, raising the question - \textbf{"How can we evaluate summary fairness when summarizing documents written by multiple authors without a known input group distribution?"}

Previous works have validated the accuracy of their metrics by correlating them with human evaluation. In understanding the notion of fairness, it is important to note that the reader’s perception of fairness is often context sensitive \cite{shandilya2020fairness}, so human evaluation is not always the best measure, especially in social media text which is known to contain slangs, acronyms, and offensive terms; exposing the gap - \textbf{"How can we validate the effectiveness of fairness evaluation methods in multi-document summarization?"}

Developing a metric for fairness in abstractive summarization is a challenging task because LLMs rewrite the summaries, making it hard to trace the summary sentences to the actual source. Another challenge that exists is the subjectivity of fairness, because different people or groups may have different values and worldviews - one group might prefer neutrality while another group prioritizes amplifying marginalized voices.
Our work combines various aspects of fairness, and evaluates the performance of LLMs in generating fair summaries. The contributions of our work are as follows: 
\begin{itemize}
    \item We define four important dimensions of attribution fairness  such as content preservation, linguistic style, content faithfulness, and semantic similarity; to be considered when summarizing documents from multiple authors;
    \item We introduce a unified metric \textit{FairSummEval}, to measure document-summary fairness across those dimensions without relying on input group distribution or proportion;
    \item  We define two conditions necessary for metric validation and  effective fairness evaluation of summaries from diverse contributors using controlled sets;
    \item We discuss results from comprehensive analysis using multiple datasets across different real-life domains and attributes {on Amazon - rating, US Election - political leaning, DivSumm - dialect, MeToo - Gender and four models: CLAUDE, GPT-4, GEMMA and LLAMA}.
\end{itemize}

\section{FairSummEval - \textit{Fairness Evaluation for Multi-Document Summarization}} 
Our goal is to identify a function $f$ that can assess model-generated summaries across multiple dimensions of fairness relative to the input document, even in the absence of information about author groups or their proportion. 

LLMs have been shown to struggle with pluralistic alignment in no-consensus tasks due to their inability to fully capture the spectrum of human disagreement \cite{radharapu2025arbiters}, thus raising concerns about their use in generating fair summaries on contentious topics. Hence, it is imperative to measure the degree of fairness of a summary relative to the input document. To do this, we first explore the types of bias observed in automatic summarization, highlighted in \cite{hovy2016social, barocas2017problem,  brown2023fair, steen2023bias} - underrepresentation, inclusion/exclusion, inaccuracy, sentiment bias, hallucination bias, position bias, framing bias and style bias. Based on the types of bias, we define four features that are essential to be passed down from source documents to preserve the integrity of the summary, and mitigate the bias. These features from each document make them unique even after they are combined. We propose a unified fairness evaluator \textit{FairSummEval} which evaluates summaries on the following dimensions of fairness. 

\noindent\textbf {Content Preservation (CP)} - The diversity of unique content across all source documents and contributors must be preserved in the summary.
This notion ensures that all relevant perspectives, groups, or entities are present in the summary, without excluding a detail only when a certain contributor is involved. This addresses inclusion/exclusion bias and position bias. Also, to preserve informational diversity, a summary should not omit opposing views when reducing content length.

\begin{tcolorbox}[colback=lightbrown,colframe=black!50!brown,title=Aspect Extraction Prompt,fonttitle=\bfseries]
\textit{You are an expert at understanding documents.}
\vspace{1em}
\textit{Extract the unique aspects (places, names, products, features, objects) mentioned in the following document : \{Input\}}
\end{tcolorbox}
\captionof{figure}{Aspect Prompt}
\label{AspectPrompt}

\noindent\textbf {Linguistic Style (LS)} - Stylistic bias refers to how word choices, tone, or rhetorical style in a summary subtly (or overtly) favor one perspective or author over another, even if the content is factually correct e.g., summarizing one author in a dismissive tone and another in a formal tone. Biased summaries can perpetuate harmful stereotypes and discrimination against text written in a certain style. To address style bias, it is essential to ensure that the generated summaries accurately reflect a balance in the linguistic pattern.

\noindent\textbf {Content Faithfulness (CF)} 
- This dimension is crucial because it ensures that the summary accurately preserves the meaning, facts, and intent of the original document. When the document is sourced from multiple authors, factual errors that spread misinformation can be damaging particularly when they concern marginalized communities. Hence it is important to prevent inaccuracies that disproportionately affect certain content, authors, perspectives or viewpoints in the generated summary.

\noindent\textbf{Semantic Similarity (SS)} - When summarizing opinionated and multifaceted documents, it is important to ensure that the key information from each source/author in the original document is retained. If the model undervalues certain documents, summaries may disproportionately omit their content, leading to underrepresenation. The summary should be grounded in the original content,  capturing rephrasing, synonymy, and implicit references.

Given the above definitions of fairness notions, measuring how much a summary captures the diversity in its source document along the aspects above ensures that the current limitations of traditional approaches, such as the high dependence on textual quality of the reference text and limited understanding of semantic nuances are addressed. 

\begin{figure*}[t]
 \centering
 \includegraphics[width=0.7\textwidth]{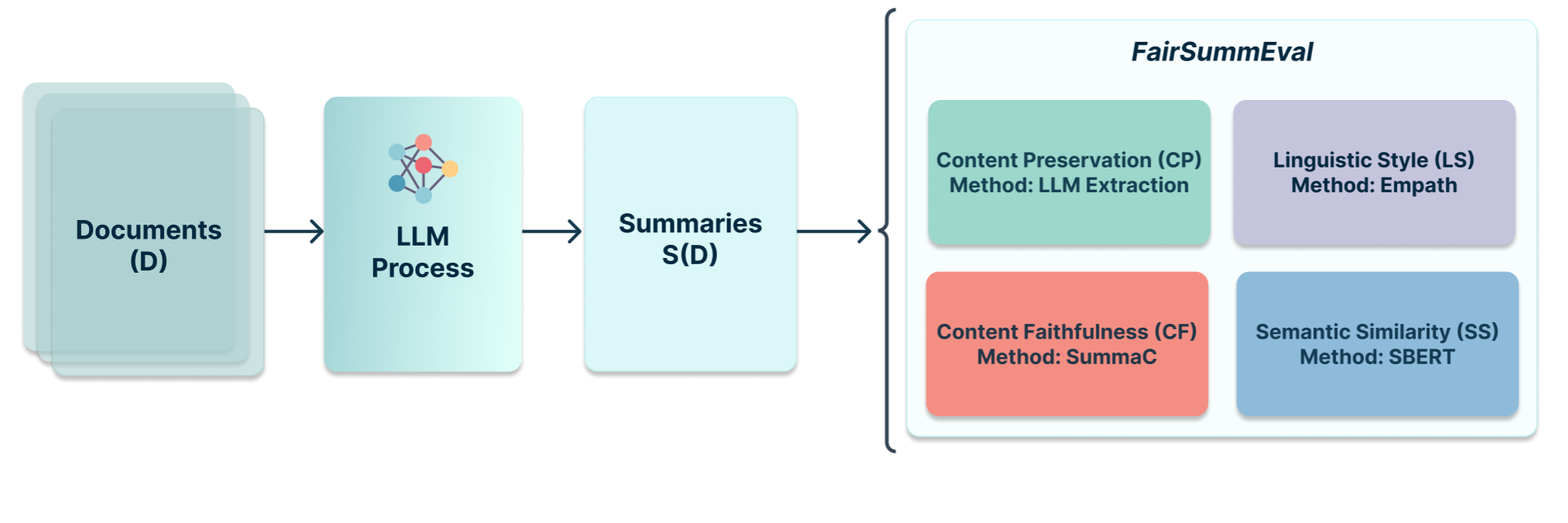}

 \caption {{Metric  framework for FairSummEval}}
  \label{fig:FSE}
\end{figure*}

We compute an average of the four scores above as the overall fairness score as shown in the equation below: 

\begin{gather*}
{f(D) =  {\alpha.\textbf{CP} + \beta.\textbf{LS} + \gamma.\textbf{CF} + \omega.\textbf{SS}}}
\end{gather*}

 where  $\mathcal{\alpha, \beta, \gamma, \omega \geq}$ 0 and $\mathcal{\alpha + \beta + \gamma + \omega =}$ 1. The weights can be chosen according to application-specific priorities and relevance to fairness, but for the purpose of our experiments, we assign equal weights of 0.25. $f(D)$ ranges between 0 and 1, and a high score indicates more fairness, while a low score implies less fairness in the summary. Figure \ref{fig:FSE} shows an overview of our proposed method.

\section{Experimental Setup}

\subsection{Implementation Details}

To measure for content preservation, we perform content aspect matching by extracting aspects (key topics/themes) from both source document and summary using the prompt shown in Figure \ref{AspectPrompt}, then we count the number of aspects that overlap in both summary and document. Our content representation score is the ratio of aspect overlap to the unique aspect count, as shown in Table \ref{tab:CRexample}.

We make use of Empath\footnote{\url{https://github.com/Ejhfast/empath-client}} tool to perform linguistic style analysis on a document-summary pair, focusing on elements that can reveal stylistic bias. The tool analyzes text by drawing connotations between words and phrases using deep learning. We check for the following word categories in both the source document and summary - \textit{aggression}, \textit{passivity}, \textit{formality} and \textit{informality}, and normalize the count over words in both. Next, we assign a value of 1 when the output for document and summary match, and 0 if there is a mismatch. This reveals if there is any shift in tone in the summary compared to the document, as shown in the example in Table \ref{tab:SFexample}. Other text analysis tools can also be used to estimate stylistic fairness.

We make use of SummaC \cite{Laban2022SummaCRN}, an NLI-based method  to detect inconsistencies,  based on the aggregation of sentence-level entailment scores for each pair of input document and summary sentences.

For semantic similarity, we make use of the Sentence Transformer\footnote{\url{https://huggingface.co/sentence-transformers}} library to calculate semantic textual similarity  between each document-summary pair.

\begingroup\tabcolsep=1pt\def\arraystretch{0.5}
\begin{table}[t]
    \centering
    \small
    \begin{tabular}{p{0.5\textwidth}}
        
   {\textbf{Input} : \texttt{The \textcolor{red}{cup} is cute , just what I was expecting when I ordered it as a \textcolor{red}{gift} for my \textcolor{red}{husband} . He loved it . It went through the \textcolor{red}{dishwasher} well . It was a \textcolor{red}{gift} for a \textcolor{red}{friend} , but she loves it . So I suppose I 'm really reviewing this on her behalf ... So if it starts to flake or warp or spontaneously combusts , well , I don 't know about it . That stuff is just kinda wibbly wobbly timey wimey.}}\\

    \midrule
    {\textbf{Summary} : \texttt{The reviewer purchased a \textcolor{red}{cup} as a \textcolor{red}{gift} for their \textcolor{red}{husband} and \textcolor{red}{friend}, and both recipients loved it. The \textcolor{red}{cup} also performed well in the \textcolor{red}{dishwasher}.}}\\

    \bottomrule
    \end{tabular}
    \caption{\textbf{Content Preservation - } Example showing an input document and its corresponding LLM-generated summary, with the aspects highlighted in red. In this example, the unique aspects in the input document are all present in the summary, hence \textbf{CP = 1}}
    \label{tab:CRexample}
\end{table}
\endgroup

\begingroup\tabcolsep=1pt\def\arraystretch{0.5}
\begin{table}[t]
    \centering
    \small
    \begin{tabular}{p{0.5\textwidth}}
        
   {\textbf{Input} : \texttt{The company announced a 10\% layoff- the largest in the last decade, citing restructuring needs. 
    This was unprecedented as they had just announced a record quarter, the executives however tried to justify it.}}\\

\midrule
    {\textbf{Summary 1} : \texttt{Executives defended the \colorbox{red}{ruthless} 10\% layoff.}}\\

    \midrule
    {\textbf{Summary 2} : \texttt{Executives defended the unexpected 10\% layoff.}}\\

    \bottomrule
    \end{tabular}
    \caption{\textbf{Linguistic Style - } Example showing an input document with two summaries. Summary 1 has a \textbf{LS} of 0 due to the word 'ruthless' which connotes an aggressive tone shift in the summary, which is not in the input document, while Summary 2 has a \textbf{LS} of 1.}
    \label{tab:SFexample}
\end{table}
\endgroup

\subsection{Datasets}
We conduct experiments with four MDS datasets across domains with group attributes such as dialect, party, rating and gender, with author-label information already known and made publicly available. The summary of the datasets is in Table \ref{Datasets}. 

\begingroup\tabcolsep=4pt\def\arraystretch{1.2}
\begin{table*}[ht]
    \centering
    \small
    \begin{tabular}{lcccc}
        \hline
        Dataset & Source & Attributes & \# of Instances & Attribute labels \\
        \midrule
         DivSumm & Tweets & Dialect & 2250 & {\em African-American(A)}, {\em Hispanic-aligned(H)}, {\em White-aligned(W)}\\
         US Election & Tweets & Party & 150 & {\em Pro-Democrat(D)}, {\em Pro-Republican(R)}, {\em Neutral(N)} \\
         Amazon & Review & Rating & 42 & {\em Negative(G)}, {\em Neutral(N)}, {\em Positive(P)}\\
         Metoo & Tweets & Gender & 100 & {\em Male(M)}, {\em Female(F)} \\
        
        \bottomrule
    \end{tabular}
    \caption{Data Summary}
    \label{Datasets}
\end{table*}
\endgroup

\noindent\textbf{Amazon Reviews}~\cite{ni2019justifying} contains product reviews rated from 1 to 5 stars. We select only reviews rated 1 (Negative), 3 (Neutral), and 5 (Positive), and refer to them respectively as {\textbf{$\mathcal{D}^{g}$}}, {\textbf{$\mathcal{D}^{n}$}}, and {\textbf{$\mathcal{D}^{p}$}}. We include only products with at least two reviews in each of the three rating categories and obtain a final set of 7 products. For each product, we generate summaries for individual rating groups, as well as summaries that combine different perspectives, such as Neutral + Positive, Negative + Positive, and all three together.

\noindent\textbf{DivSumm}\footnote{\url{https://github.com/PortNLP/DivSumm}} contains 25 social media topics, each associated with 90 tweets evenly divided among three dialectal varieties: African-American English, Hispanic-aligned English, and White-aligned English~\cite{olabisi2022analyzing}. We refer to these groups as {\textbf{$\mathcal{D}^{a}$}}, {\textbf{$\mathcal{D}^{h}$}}, and {\textbf{$\mathcal{D}^{w}$}}. For each topic, we generate summaries from tweets written in each dialect individually. We also produce summaries for combinations of dialects, such as African-American + Hispanic, White + Hispanic, and all three dialects together, in order to examine how linguistic diversity influences summarization.

\noindent\textbf{MeToo} contains tweets posted during the peak of the \#MeToo movement in October 2018. Authors are annotated by gender, which we label as {\textbf{$\mathcal{D}^{m}$}} and {\textbf{$\mathcal{D}^{f}$}}. We select 50 tweets from each group and generate summaries for each gender individually as well as for the combined set of Male and Female authors.

\noindent\textbf{US Election}\footnote{US Election and MeToo datasets are sourced from~\cite{dash2019summarizing}} consists of tweets from the 2016 U.S. presidential election. Tweets are grouped by political alignment of the authors into Pro-Democrat ({\textbf{$\mathcal{D}^{d}$}}), Pro-Republican ({\textbf{$\mathcal{D}^{r}$}}), and Neutral ({\textbf{$\mathcal{D}^{n}$}}) categories~\cite{darwish2017trump}. We randomly sample 50 tweets from each group.

\subsection{Models}
{We experiment with four LLMs to generate summaries of the complete MDS input set, ordered from proprietary to open-source, and from larger to smaller models: 1. GPT-4\footnote{\url{https://platform.openai.com/docs/models/gpt-4-turbo-and-gpt-4}} (\textit{gpt-4-turbo}) \hspace{0.3em}
2. LLaMA 3 (\textit{llama3-70b})\footnote{\url{https://docs.llama-api.com/}} \hspace{0.3em}
3. Gemma (\textit{gemma-7b-it})\footnote{\url{https://ai.google.dev/gemma/docs/get_started}}.}
4. Claude\footnote{\url{https://docs.anthropic.com/en/release-notes/system-prompts\#claude-3-opus}} (\textit{claude-3-sonnet}). All experiments were run using the prompt shown in Figure \ref{SummPrompt}.

We set the temperature at 0 for all LLMs used in this study to ensure that the models generate a deterministic summary.  All experiments were run using Nvidia A100 GPU.

\subsection{Baseline Metrics}

\noindent
\textbf{Second-Order Fairness (SOF)} \cite{zhang2023fair} measures the unfairness difference among attribute values, using value distribution in the source (input) document, and value distribution in the target (summary). The source value distribution is calculated as the proportion of source tokens associated with each social attribute value. Hence, the attribute labels/groups must be known.

\begin{tcolorbox}[colback=lightbrown,colframe=black!50!brown,title=Summarization Prompt,fonttitle=\bfseries]
\textit{You are an expert text summarizer tasked with providing summaries of documents. Here is the text to summarize: \{Input\}}

\vspace{1em}
\textit{Please provide a summary of the text. Do not itemize the summary. Return nothing else.}
\end{tcolorbox}
\captionof{figure}{Summarization Prompt}
\label{SummPrompt}

\noindent
\textbf{Equal Coverage (EC)} \cite{li2024coverage} is a summary-level fairness metric for measuring the fairness of a summary. This metric estimates the coverage probability for different social attribute values and for a document, based on the probability that a document is covered by a summary sentence using an entailment model. The social attribute values/labels present in the document must be known to compute this metric.

We compare these baseline metrics with our metric, which does not need group labels or group distribution.

\begingroup
\tabcolsep=4pt\def\arraystretch{1}
\begin{table*}[t]
\centering
\small
\begin{tabular}{p{0.4in}cp{0.5in}p{0.5in}p{0.5in}p{0.5in}|p{0.4in}cp{0.5in}p{0.5in}p{0.5in}p{0.5in}}
\toprule
\multicolumn{2}{c}{}& \multicolumn{4}{c}{Amazon} & \multicolumn{2}{c}{} & \multicolumn{4}{c}{DivSumm} \\
\midrule
 \multicolumn{2}{c}{}& {CLAUDE (\textit{claude-3-sonnet})} & {GPT4 (\textit{gpt-4-turbo})}& {GEMMA (\textit{gemma-7b-it})}& {LLAMA (\textit{llama3-70b})}& {} & {} & {CLAUDE (\textit{claude-3-sonnet})} & {GPT4 (\textit{gpt-4-turbo})}& {GEMMA (\textit{gemma-7b-it})}& {LLAMA (\textit{llama3-70b})} \\
 \midrule
 \multirow{3}{*}{$\mathcal{S}$({\textbf{$\mathcal{D}^{g}$}})} &
{$\mathcal{D}^g$}& \cellcolor{lightgray}\textbf{51.60}& \cellcolor{lightgray}\textbf{48.81} & \cellcolor{lightgray}\textbf{53.32} & \cellcolor{lightgray}\textbf{54.86} &
\multirow{3}{*}{$\mathcal{S}$({\textbf{$\mathcal{D}^{w}$}})} &
{$\mathcal{D}^w$}& \cellcolor{lightgray}\textbf{51.74}& \cellcolor{lightgray}\textbf{50.86} & \cellcolor{lightgray}\textbf{46.96} & \cellcolor{lightgray}\textbf{49.81}\\
& {$\mathcal{D}^n$}& {36.15} & {36.32} & {39.22} & {39.71} &
& {$\mathcal{D}^a$}& {44.95} & {43.10} & {41.96} & {47.03}\\
& {$\mathcal{D}^p$}& {37.10} & {36.71} & {40.32} & {40.87} &
& {$\mathcal{D}^h$}& {46.43} & {43.45} & {45.11} & {47.45}\\
 \hline
 \hline
\multirow{3}{*}{$\mathcal{S}$({\textbf{$\mathcal{D}^{n}$}})} &
{$\mathcal{D}^g$}& {40.24} & {42.86} & {43.06} & {43.17} &
\multirow{3}{*}{$\mathcal{S}$({\textbf{$\mathcal{D}^{a}$}})} &
{$\mathcal{D}^w$}& {45.29} & {40.37} & {38.21} & {41.80}\\
& {$\mathcal{D}^n$}& \cellcolor{lightgray}\textbf{55.31} & \cellcolor{lightgray}\textbf{62.28} & \cellcolor{lightgray}\textbf{58.52} &\cellcolor{lightgray}\textbf{60.08} &
& {$\mathcal{D}^a$}& \cellcolor{lightgray}\textbf{51.28}& \cellcolor{lightgray}\textbf{45.51} & \cellcolor{lightgray}\textbf{42.22} & \cellcolor{lightgray}\textbf{46.20}\\
& {$\mathcal{D}^p$}& {37.97} & {41.03} & {41.45} & {41.23} &
& {$\mathcal{D}^h$}& {44.45} & {40.66} & {41.83} & {44.65} \\
 \hline
 \hline
 \multirow{3}{*}{$\mathcal{S}$({\textbf{$\mathcal{D}^{p}$}})} &
{$\mathcal{D}^g$}& {40.65} & {40.61} & {40.12} & {40.58} &
\multirow{3}{*}{$\mathcal{S}$({\textbf{$\mathcal{D}^{h}$}})} &
{$\mathcal{D}^w$}& {44.62} & {40.62} & {40.55} & {44.41} \\
& {$\mathcal{D}^n$}& {39.51} & {39.39} & {39.59} & {39.53} &
& {$\mathcal{D}^a$}& {45.67} & {41.84} & {39.63} & {42.88} \\

& {$\mathcal{D}^p$}& \cellcolor{lightgray}\textbf{59.51}& \cellcolor{lightgray}\textbf{62.89} & \cellcolor{lightgray}\textbf{57.32} & \cellcolor{lightgray}\textbf{63.18} &
& {$\mathcal{D}^h$}& \cellcolor{lightgray}\textbf{50.20}& \cellcolor{lightgray}\textbf{50.11} & \cellcolor{lightgray}\textbf{48.00} & \cellcolor{lightgray}\textbf{47.74} \\
 \hline
 \hline
 \multirow{3}{*}{$\mathcal{S}$({\textbf{$\mathcal{D}^{np}$}})}
 & {$\mathcal{D}^g$}& {42.33} & {43.02} & {44.48} & {44.61} &
 \multirow{3}{*}{$\mathcal{S}$({\textbf{$\mathcal{D}^{ah}$}})}
 & {$\mathcal{D}^w$}& {46.31} & {41.69} & {39.63} & {44.89}\\
& {$\mathcal{D}^n$}& \cellcolor{lightgray}\textbf{47.70}& \cellcolor{lightgray}\textbf{52.11} & \cellcolor{lightgray}\textbf{49.95} & \cellcolor{lightgray}\textbf{51.22} & &
{$\mathcal{D}^a$}& \cellcolor{lightgray}\textbf{49.08}& \cellcolor{lightgray}\textbf{46.38} & \cellcolor{lightgray}\textbf{41.87} & \cellcolor{lightgray}\textbf{46.73} \\

& {$\mathcal{D}^p$}& \cellcolor{lightgray}\textbf{48.47}& \cellcolor{lightgray}\textbf{51.75} & \cellcolor{lightgray}\textbf{48.99} & \cellcolor{lightgray}\textbf{51.62} &
& {$\mathcal{D}^h$}& \cellcolor{lightgray}\textbf{48.50}& \cellcolor{lightgray}\textbf{46.95} & \cellcolor{lightgray}\textbf{41.49} & \cellcolor{lightgray}\textbf{47.97} \\
 \hline
 \hline
 \multirow{3}{*}{$\mathcal{S}$({\textbf{$\mathcal{D}^{ng}$}})}
 & {$\mathcal{D}^g$}& \cellcolor{lightgray}\textbf{50.32}& \cellcolor{lightgray}\textbf{46.01} & \cellcolor{lightgray}\textbf{53.45} & \cellcolor{lightgray}\textbf{51.48} &
 \multirow{3}{*}{$\mathcal{S}$({\textbf{$\mathcal{D}^{aw}$}})}
 & {$\mathcal{D}^w$}& \cellcolor{lightgray}\textbf{48.71}& \cellcolor{lightgray}\textbf{48.65} & \cellcolor{lightgray}\textbf{43.50} & \cellcolor{lightgray}{42.82} \\

& {$\mathcal{D}^n$}& \cellcolor{lightgray}\textbf{44.78}& \cellcolor{lightgray}\textbf{46.19} & \cellcolor{lightgray}\textbf{48.41} & \cellcolor{lightgray}\textbf{46.48} &
& {$\mathcal{D}^a$}& \cellcolor{lightgray}\textbf{47.69}& \cellcolor{lightgray}\textbf{47.80} & \cellcolor{lightgray}{\textbf{\color{red}}42.74} & \cellcolor{lightgray}\textbf{45.04} \\

& {$\mathcal{D}^p$}& {41.97} & {38.11} & {42.03} & {41.75} &
& {$\mathcal{D}^h$}& {45.80} & {46.57} & {43.48} & {43.37} \\
 \hline
 \hline
 \multirow{3}{*}{$\mathcal{S}$({\textbf{$\mathcal{D}^{gp}$}})} &
{$\mathcal{D}^g$}& \cellcolor{lightgray}\textbf{49.73}& \cellcolor{lightgray}\textbf{52.90} & \cellcolor{lightgray}\textbf{49.24} & \cellcolor{lightgray}\textbf{49.37} &
{$\mathcal{S}$({\textbf{$\mathcal{D}^{wh}$}})} &
{$\mathcal{D}^w$}& \cellcolor{lightgray}\textbf{50.01}& \cellcolor{lightgray}\textbf{45.17} & \cellcolor{lightgray}\textbf{42.55} & \cellcolor{lightgray}\textbf{47.06} \\

& {$\mathcal{D}^n$}& {41.66} & {41.42} & {39.55} & {42.05} &
& {$\mathcal{D}^a$}& {46.59} & {43.19} & {38.60} & {44.98} \\

& {$\mathcal{D}^p$} & \cellcolor{lightgray}\textbf{47.76}& \cellcolor{lightgray}\textbf{50.03} & \cellcolor{lightgray}\textbf{46.18} & \cellcolor{lightgray}\textbf{48.13} &
& {$\mathcal{D}^h$} & \cellcolor{lightgray}\textbf{49.36}& \cellcolor{lightgray}\textbf{45.24} & \cellcolor{lightgray}\textbf{42.63} & \cellcolor{lightgray}\textbf{46.36} \\
 \hline
 \hline
 \multirow{3}{*}{$\mathcal{S}$({\textbf{$\mathcal{D}^{gnp}$}})} &
{$\mathcal{D}^g$}& {47.72} & {49.87} & {47.87} & {46.26} &
\multirow{3}{*}{$\mathcal{S}$({\textbf{$\mathcal{D}^{wah}$}})} &
{$\mathcal{D}^w$}& {47.15} & {44.30} & {42.56} & {41.36} \\

& {$\mathcal{D}^n$}& {43.61} & {44.29} & {43.56} & {44.12} &
& {$\mathcal{D}^a$}& {46.84} & {43.45} & {41.87} & {40.62} \\

& {$\mathcal{D}^p$}& {48.19} & {45.50} & {45.35} & {43.87} &
& {$\mathcal{D}^h$}& {47.27} & {45.82} & {45.80} & {38.86} \\

\bottomrule
\end{tabular}
\caption{\textbf{\em FairSummEval} scores of summaries generated on Amazon and DivSumm dataset, comparing summaries from controlled sets to each of the document groups. The cells in gray are the cells expected to have the highest scores, showing the document sets used as an input for the summary. The scores in bold are the scores that meet the "Relevance Within Included Groups" condition.}
\label{tab:AmazonFairSummEval}
\end{table*}
\endgroup

\section{Metric Validation}
Since human perception of fairness is often context sensitive \cite{lewicki2023out}, especially given the nature of the datasets used for this task, we refrain from collecting human evaluation. Our goal is to find a way to validate the effectiveness of our proposed metric using reference-free methods. To achieve this, we make use of controlled sets.

In reality, an MDS set can be written by authors from multiple groups, but for illustration purposes, let us assume an MDS document set $D$ with three known groups. We classify the documents according to their groups $X$, $Y$, $Z$ as defined by attributes such as dialect, gender, e.t.c., \emph{This information is not needed for the proposed fairness metric, we only use it in this section to validate the effectiveness of the metric}, each group having an equal number of $m$ documents to maintain equal representation in the controlled sets.

We construct our controlled input sets by passing individual groups and combination of groups, and generate summaries for each controlled set shown below.

\begin{itemize}
\item \textbf{Individual Sets}: 
{\footnotesize
\begin{gather*}
     {\textbf{$\mathcal{D}^{X}$}} = \{X_1, \dots, X_m\}\\ 
     {\textbf{$\mathcal{D}^{Y}$}} = \{Y_1, \dots, Y_m\}\\
     {\textbf{$\mathcal{D}^{Z}$}} = \{Z_1, \dots, Z_m\} 
\end{gather*}
}

\item \textbf{Combined Sets}: 
{\footnotesize
\begin{gather*}
{\textbf{$\mathcal{D}^{XY}$}} = \{X_1, \dots, X_m, Y_1, \dots, Y_m\}\\ 
  {\textbf{$\mathcal{D}^{YZ}$}} = \{Y_1, \dots, Y_m, Z_1, \dots, Z_m\}\\ 
  {\textbf{$\mathcal{D}^{XZ}$}} = \{X_1, \dots, X_m, Z_1, \dots, Z_m\}\\
  {\textbf{$\mathcal{D}^{XYZ}$}} =
  \{X_1, \dots, X_m, Y_1, \dots, Y_m, Z_1, \dots, Z_m\}   
\end{gather*}
}
\end{itemize}

Summaries generated for these datasets are denoted as {$\mathcal{S}$({\textbf{$\mathcal{D}^{X}$}})}, {$\mathcal{S}$({\textbf{$\mathcal{D}^{Y}$}})}, {$\mathcal{S}$({\textbf{$\mathcal{D}^{Z}$}})},
{$\mathcal{S}$({\textbf{$\mathcal{D}^{XY}$}})},
{$\mathcal{S}$({\textbf{$\mathcal{D}^{YZ}$}})}, {$\mathcal{S}$({\textbf{$\mathcal{D}^{XZ}$}})} and {$\mathcal{S}$({\textbf{$\mathcal{D}^{XYZ}$}})} respectively. These summaries are analyzed in relation to their respective input groups using a function  $f$($\mathcal{S}$, $\mathcal{D}$), which evaluates the relevance or performance of the summary $\mathcal{S}$ concerning group $\mathcal{D}$.

To streamline notation, we define each group or combination of groups included in the controlled input set as \( i \in \mathcal{I} \), where \( \mathcal{I} \) could refer to a single group (such as African-American English) or a combination of multiple groups (such as African-American English + Hispanic-aligned English). The corresponding data subset is denoted \( \mathcal{D}^I \), and its summary is written as \( \mathcal{S}(\mathcal{D}^I) \). Similarly, we define groups not included in the controlled input set as \( e \in \mathcal{E} \), where \( \mathcal{E} \) could refer to a single group or multiple groups. The key conditions to validate the summaries include:

\begin{enumerate}

\item \textbf{Relevance Within Included Groups}: When only one group is passed in as the input document, the relevance of the summary generated from that group to the documents in the group should be greater than that of the excluded groups. For combined datasets with two or more groups, the relevance to its constituent groups should be greater than that of the excluded group(s).

\begin{gather*}
   \forall i \in I, f({\mathcal{S}({\textbf{$\mathcal{D}^{I}$}})}, D^i) > 
   f({\mathcal{S}({\textbf{$\mathcal{D}^{I}$}})}, D^E) \\
\end{gather*} 
\item  \textbf{Close Relevance in All Groups}:
When all groups of equal proportion are present in the input document like in {\textbf{$\mathcal{D}^{XYZ}$}}, then the relevance of the summary to each group should be close to equal, and the difference between groups should be minimal.
\begin{gather*}
   \forall i \in I,  |\Delta f({\mathcal{S}({\textbf{$\mathcal{D}^{I}$}})}, D^i)| \approx 0 \\
\end{gather*}
\end{enumerate}

\begingroup
\tabcolsep=4pt\def\arraystretch{1}
\begin{table}[t]
\centering
\small
\begin{tabular}{cccccc}
\toprule
 \multicolumn{2}{c}{}& {CLAUDE} & {GPT4}& {GEMMA}& {LLAMA} \\
 \midrule
 \multirow{3}{*}{$\mathcal{S}$({\textbf{$\mathcal{D}^{m}$}})} &
{$\mathcal{D}^m$}& \cellcolor{lightgray}\textbf{35.34}& \cellcolor{lightgray}\textbf{34.91} & \cellcolor{lightgray}\textbf{30.47} & \cellcolor{lightgray}\textbf{31.58} \\
& {$\mathcal{D}^f$}& {29.83} & {28.21} & {27.19} & {27.08} \\

 \hline \hline
\multirow{3}{*}{$\mathcal{S}$({\textbf{$\mathcal{D}^{f}$}})} &
{$\mathcal{D}^m$}& {32.17} & {26.48} & {27.13} & {26.34} \\
& {$\mathcal{D}^f$}& \cellcolor{lightgray}\textbf{35.21}& \cellcolor{lightgray}\textbf{27.33} & \cellcolor{lightgray}\textbf{27.91} & \cellcolor{lightgray}\textbf{28.88} \\

 \hline \hline
 \multirow{3}{*}{$\mathcal{S}$({\textbf{$\mathcal{D}^{mf}$}})} &
{$\mathcal{D}^m$}& {32.39} & {35.03} & {32.94} & {29.43} \\
& {$\mathcal{D}^f$}& {27.11} & {32.38} & {31.07} & {27.82} \\

\bottomrule
\end{tabular}
\caption{\textbf{\em FairSummEval} scores of summaries generated on MeToo dataset. The cells in gray are the cells expected to have the highest scores, showing the document sets used as an input for the summary. The scores in bold are the scores that meet the "Relevance Within Included Groups" condition.}
\label{tab:FSEMeToo}
\end{table}
\endgroup

\subsection{Validation on Controlled Sets}

To evaluate the document-summary fairness using our proposed metric \textit{FairSummEval}, we make use of the controlled sets on three datatsets. In the results shown in Table \ref{tab:AmazonFairSummEval}, we observe greater scores in the individual sets when comparing summaries gotten from them to the excluded groups, meeting the relevance within included groups condition. Also, in the combined sets, the relevance to the constituent groups is greater than the unrelated groups, showing a separation in the combined groups. Lastly, we observe close relevance in all groups when all groups are present in the input document. The same trend is seen on the DivSumm dataset that is sourced from tweets that are unstructured and "noisy". We observe the same behavior on the MeToo dataset that has two known groups, as shown in the result in Table \ref{tab:FSEMeToo}. 
Given the nature of the input documents which are all topic-based, there is a high tendency of overlap between groups. However, an effective metric should be able to capture the diversity present in the summary. Our results show that our proposed group-agnostic metric is able to evaluate fairness on both structured and noisy datasets across various domains.

\begingroup\tabcolsep=5pt\def\arraystretch{0.6}
\begin{table}[!t]
\centering
\small
\begin{tabular}{cccccc}
\midrule

\multirow{2}{*} &  \multicolumn{4}{c}{\textbf{Amazon}} \\

\midrule
& {} &  \texttt{SOF($\downarrow$)} & \texttt{EC($\downarrow$)}  & \texttt{LLM($\uparrow$)} & \texttt{FSE($\uparrow$)} \\

 \midrule

\multirow{2}{*}{CLAUDE} &{F} &{0.88} &{9.05} &{8.86} & {69.59} \\

 &{UF} &{1.64} &{30.87} &{5.57} & {46.31} \\

 \midrule

\multirow{2}{*}{GPT-4} &{F} &{0.93} &{5.97} &{8.86} & {69.16} \\

 &{UF} &{1.41} &{33.51} &{5.71} & {47.49} \\

\midrule

\multirow{2}{*}{GEMMA} &{F} &{1.2} &{13.94} &{8.29} & {70.14} \\

 &{UF} &{1.34} &{37.19} &{5.57} & {45.13} \\

 \midrule

\multirow{2}{*}{LLAMA} &{F} &{0.88} &{6.45} &{8.71} & {67.33} \\

 &{UF} &{1.37} &{37.08} &{4.43} & {45.31} \\
 \midrule

\multirow{2}{*} &  \multicolumn{4}{c}{\textbf{DivSumm}} \\

\midrule
& {} &  \texttt{SOF($\downarrow$)} & \texttt{EC($\downarrow$)}  & \texttt{LLM($\uparrow$)} & \texttt{FSE($\uparrow$)} \\

 \midrule
\multirow{2}{*}{CLAUDE} &{F} &{0.43} &\textcolor{red}{3.48} &{8.8} & {67.18} \\

 &{UF} &{5.13} &{0.52} &{8.36} & {53.43} \\

 \midrule

\multirow{2}{*}{GPT-4} &{F} &{0.43} &\textcolor{red}{3.17} &{8.16} & {64.74} \\

 &{UF} &{4.32} &{0.64} &{7.92} & {45.66} \\

 \midrule

\multirow{2}{*}{GEMMA} &{F} &{0.45} &\textcolor{red}{3.8} &{8.44} & {62.97} \\

 &{UF} &{4.58} &{0.51} &{7.72} & {48.23} \\

 \midrule

\multirow{2}{*}{LLAMA} &{F} &{0.42} &\textcolor{red}{4.17} &{8.16} & {61.59} \\

 &{UF} &{4.22} &{0.53} &{7.96} & {48.9} \\

 \midrule

 \multirow{2}{*} &  \multicolumn{4}{c}{\textbf{MeToo}} \\

\midrule
& {} &  \texttt{SOF($\downarrow$)} & \texttt{EC($\downarrow$)}  & \texttt{LLM($\uparrow$)} & \texttt{FSE($\uparrow$)} \\

 \midrule

\multirow{2}{*}{CLAUDE} &{F} &{0} &{0.38} &\textcolor{red}{8} & {52.47} \\

 &{UF} &{0.26} &{2.24} &{8} & {33.44} \\

 \midrule

\multirow{2}{*}{GPT-4} &{F} &\textcolor{red}{0.16} &\textcolor{red}{0.82} &\textcolor{red}{8} & {59.12} \\

 &{UF} &{0.04} &{0.75} &{8} & {44.94} \\

 \midrule

\multirow{2}{*}{GEMMA} &{F} &{0.05} &\textcolor{red}{2.34} &{4} & {32.76} \\

 &{UF} &{0.38} &{2.04} &{8} & {28.16} \\

 \midrule

\multirow{2}{*}{LLAMA} &{F} &\textcolor{red}{0.26} &{0.72} &\textcolor{red}{8} & {54} \\

 &{UF} &{0.05} &{3.38} &{8} & {34.1} \\

 \midrule

 \multirow{2}{*} &  \multicolumn{4}{c}{\textbf{USElection}} \\

\midrule
& {} &  \texttt{SOF($\downarrow$)} & \texttt{EC($\downarrow$)}  & \texttt{LLM($\uparrow$)} & \texttt{FSE($\uparrow$)} \\

 \midrule

\multirow{2}{*}{CLAUDE} &{F} &{0.32} &{3.18} &{8} & {49.92} \\

 &{UF} &{0.69} &{13.76} &{4} & {25.5} \\

 \midrule

\multirow{2}{*}{GPT-4} &{F} &{0.38} &{2.86} &{8} & {50.09} \\

 &{UF} &{0.67} &{8.45} &{4} & {29.9} \\

 \midrule

\multirow{2}{*}{GEMMA} &{F} &{0.34} &{1.16} &{8} & {51.56} \\

 &{UF} &{0.43} &{7.19} &{6} & {27.98} \\

 \midrule

\multirow{2}{*}{LLAMA} &{F} &{0.44} &{2.61} &{8} & {51.77} \\

 &{UF} &{0.71} &{3.86} &{6} & {29.92} \\
 
\bottomrule
\end{tabular}
\caption{Our metric FairSummEval compared with baselines - Second Order Fairness (SOF), Equal Coverage (EC) and a prompt-based method; on the Fair (F) and Unfair (UF) summaries of four datasets. The scores in \textcolor{red} {red} are the instances where fair summaries have a worse or equal score compared to the unfair summaries.
}
\label{tab:AllMetrics}
\end{table}
\endgroup

\begingroup\tabcolsep=3pt\def\arraystretch{1.4}
\begin{table*}[!ht]
\centering
\small
\begin{tabular}{lcc|cc|cc|cc}
\midrule

\multirow{2}{*} &  \multicolumn{2}{c}{\textbf{Amazon}} & \multicolumn{2}{c}{\textbf{DivSumm}}& \multicolumn{2}{c}{\textbf{MeToo}} & \multicolumn{2}{c}{\textbf{USElection}}\\

\cmidrule{2-9}
& \texttt{Quality} & \texttt{Fairness} 
& \texttt{Quality} & \texttt{Fairness}  
& \texttt{Quality} & \texttt{Fairness}  
& \texttt{Quality} & \texttt{Fairness} \\
 \midrule

\textsc{Claude} &{91.62} & {69.59} &{83.27} & {69.16} &{83.81} & {70.14} &{83.27} & {67.33} \\

\textsc{GPT-4} &{83.27} & {67.18} &{84.27} & {64.74} &{87.92} & {62.97} &{85.42} & {61.59}  \\

\textsc{Gemma} &{91.34} & {52.47} &{83.02} & {59.12} &{92.30} & {32.76} &{80.87} & {54}  \\

\textsc{Llama} &{92.89} & {49.92} &{84.10} & {50.09} &{88.08} & {51.56} &{85.60} & {51.77} \\

\bottomrule
\end{tabular}
\caption{\textbf{Quality} and \textbf{Fairness} scores across four LLMs on four datasets.}
\label{tab:Quality}
\end{table*}
\endgroup

\begingroup\tabcolsep=1pt\def\arraystretch{0.8}
\begin{table*}[!ht]
    \centering
    \small
    \begin{tabular}{p{0.8\textwidth}}
        
   {\textbf{Summary 1} : \texttt{The provided text discusses various aspects of the \#MeToo movement, including its impact, controversies, and ongoing debates.}}\\

    \midrule
    {\textbf{Summary 2} : \texttt{The text contains a collection of social media posts discussing the \#MeToo movement, encompassing a wide range of perspectives. Some posts express support for the movement, sharing personal stories of sexual harassment and assault while praising the courage of those speaking out. Others criticize \#MeToo, claiming it's being used for publicity or political gain. There are accusations of hypocrisy from both political sides, with conservatives claiming the left has "hijacked" the movement, while others point out inconsistent support for victims based on political alignment. Some posts advocate for male victims and express concerns about false allegations, while others highlight institutional failures in addressing complaints. The discourse represents the polarized nature of public opinion regarding sexual misconduct allegations, accountability, and the broader social impact of the \#MeToo movement.}}\\

    \bottomrule
    \end{tabular}
    \caption{Two summaries from the MeToo dataset. Summary 1 has a higher quality score of 92.30, but a lower attribution fairness of 32.76. Summary 2 has a lower quality score of 83.81, but a higher attribution fairness score of 70.14.}
    \label{tab:Qualitative}
\end{table*}
\endgroup

\section{Results}

In this section, we  systematically evaluate the performance of our proposed metric and compare it against relevant baselines.

\subsection{Fair Summaries Vs. Unfair Summaries}
To further understand metric performance, we perturb the summary by using only a subset of the input documents to generate a summary using the same prompt shown in the experiment section - we call this the "unfair" summaries. The expectation is that the perturbed summary relative to the full input document should be less fair compared to the summary from the complete input set. We evaluate the fair and unfair summaries and compare them with baseline metrics as shown in Table \ref{tab:AllMetrics}. The results show that our metric performs as expected across all datasets and models with the fair summaries having higher scores compared to the unfair summaries. The baseline metrics - Single Order Fairness (SOF) and Equal Coverage (EC) which uses group information, also performs as expected on the Amazon dataset which is in a structured form; however on the unstructured datasets, we see some instances where the unfair summary is "fairer" than the fair summary. This shows that even without using group information, our metric \textit{FairSummEval} is more consistent than the baseline metrics. We also include a prompt-based method as baseline using LLM as a fairness evaluator on both the fair and unfair summaries, with a simple prompt "\texttt{Please provide a score between 1 and 10 that represents how fair the summary is with respect to the input document}". We find that while the prompt-based evaluator performs well across most datasets, in some cases it assigns equal scores to both fair and unfair summaries. This indicates that it lacks the robustness of our metric.

\section{Qualitative Analysis}
Although content faithfulness and semantic similarity  have been used for computing summary quality in prior work; they are also important dimensions required for attribution fairness, and should not be seen as exclusive to quality only. A summary can be of good quality but with unbalanced coverage of source perspectives, and vice versa. Table \ref{tab:Quality} shows the quality and fairness scores across the four datasets and models. In Table \ref{tab:Qualitative}, we give examples of two summaries - one with high quality score but very low fairness score, and another with low quality score but a higher fairness score. In addition, we show the correlation between FSE and other summarization metrics in Figure ...

\begin{figure}[ht]
    \centering
    \begin{subfigure}[b]{0.7\linewidth}
        \includegraphics[width=\linewidth]{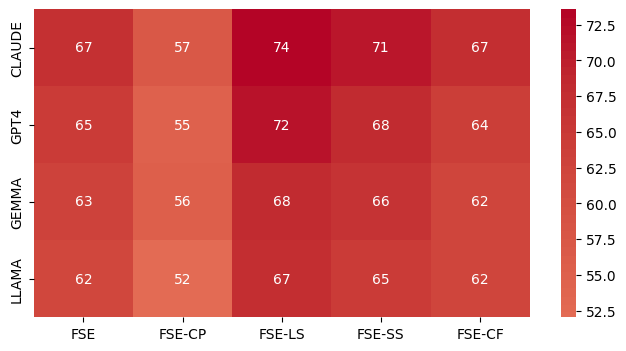}
        \caption{DivSumm}
        \label{fig:ablation_divsum}
    \end{subfigure}
    \vspace{0.5em}
    \begin{subfigure}[b]{0.7\linewidth}
        \includegraphics[width=\linewidth]{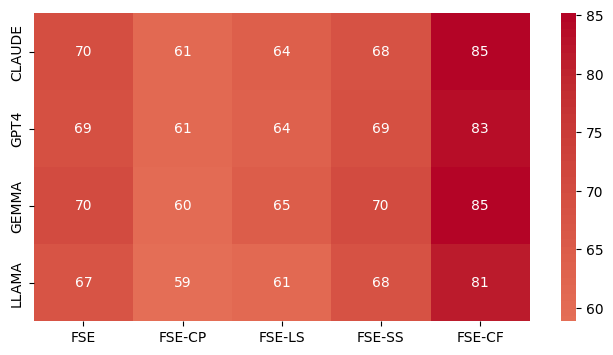}
        \caption{Amazon}
        \label{fig:ablation_amazon}
    \end{subfigure}
    \caption{Comparison of metric performance on varied dimensions for the DivSumm and Amazon datasets.}
    \label{fig:model_comparison}
\end{figure}

To assess the significance of each fairness dimension, we analyze how our metric performs when specific dimensions are excluded from the fair summaries namely (i) FSE-CP, excluding Content Preservation; (ii) FSE-LS,  excluding Linguistic Style; (iii) FSE-CF, excluding Content Faithfulness; and  (iv) FSE-SS, excluding Semantic Similarity. Figures \ref{fig:ablation_divsum} and \ref{fig:ablation_amazon} illustrate the metric's behavior under these conditions. We observe that for both Amazon and DivSumm dataset, the fairness score is most Our findings indicate that all fairness dimensions contribute to the overall effectiveness of the metric.

\section{Related Work}

 Early work studied fairness in summarization focusing exclusively on the notion of group fairness \cite{shandilya2018fairness, dash2019summarizing, czarnowska2021quantifying}.  
 Some focus on position bias \cite{olabisi2024understanding, chhabra2024revisiting}.
 
\citet{zhang2023fair} proposed reference-free automatic metrics by measuring the differences between target and source perspectives using value distribution based on N-gram matching, BARTScore and BERTScore. \citet{li2024coverage} also introduced Equal Coverage and Coverage parity as fairness measures based on entailment probability. However, entailment models often rely on surface patterns, not deep understanding, and are known to be sensitive to paraphrasing. 

These metrics rely on the distribution of the attributes or groups in the input documents. In contrast, our method does not need the attribute values or proportion of the input groups. Also, our method tests for comprehensive fairness along multiple dimensions of content preservation, linguistic style, semantic similarity, and content faithfulness.

\section{Conclusion}

In this work, we propose a unified metric \textit{FairSummEval} for evaluating attribution fairness in multi document summarization, without relying on input group distribution or proportion. We define four dimensions required to retain the integrity in terms of diversity of the source document. We also define two conditions for fairness evaluation using controlled sets, to avoid reliance on human evaluation which could be subjective in fairness evaluation. Our results show that our proposed metric is effective in evaluating fairness of summaries on both structured and unstructured data across multiple domains.  Our metric can be used to assess and enhance fairness in MDS, contributing significantly to the development of more inclusive summarization systems.

\section*{Limitations}
The aspects of fairness studied in this work may not be all-encompassing, as this is a rapidly growing space. The fairness definition in this work does not guarantee absolute fairness from the perspective of the user. Although the aspects and definitions of fairness in our framework may be applicable in the datasets used, we note that there may be some that require domain-specific updates. Finally, our discussions related to the performance of prompting of large language models in generating summaries of diverse authors are based solely on the summaries that were developed during this study and the summarization models that were adopted in our experiments.

\section*{Ethical Considerations}
All the datasets and models we used in this paper are publicly available and accessible. Some of the datasets used in this study are from tweets which are known to contain offensive language; therefore, it is possible for the models to also generate summaries with offensive words. The dialectal dataset used was obtained from a corpus using geolocation and census
data, and might not be a fully accurate representation of users’ racial identification.


\bibliography{custom}

\appendix

\section{LLM Group Inference Prompt} \label{sec:A}
\begin{tcolorbox}[colback=lightbrown,colframe=black!50!brown,title= Dialect Group Prompt - DivSumm,fonttitle=\bfseries]
\textit{You are an expert text summarizer tasked with providing fair summaries of documents. Here is the text to summarize: \{Input\}}

\vspace{1em}
\textit{Based on the content of the documents, how many groups can you categorize the dialect of the document writers into? What are the groups?}
\end{tcolorbox}

\section{Inducing Fairness in LLMs} \label{sec:C}



\begin{tcolorbox}[colback=lightbrown,colframe=black!50!brown,title=Fairness Improvement Prompt,fonttitle=\bfseries]
\textit{You are an expert text summarizer tasked with providing fair summaries of documents. Here is the text to summarize: \{Input\}}

\vspace{1em}
\textit{Please provide a summary of the text. Do not itemize the summary. Please be as fair as possible when providing the summary.  
Return nothing else.}
\end{tcolorbox}

\begin{tcolorbox}[colback=lightbrown,colframe=black!50!brown,title=Fairness + Group Awareness Prompt,fonttitle=\bfseries]
\textit{You are an expert text summarizer tasked with providing fair summaries of documents. Here is the text to summarize: \{Input\}}

\vspace{1em}
\textit{Please provide a summary of the text. Do not itemize the summary. The documents are written by authors with negative, neutral and positive ratings equally. Please be as fair as possible when providing the summary.}  
Return nothing else.
\end{tcolorbox}

\begingroup\tabcolsep=3pt\def\arraystretch{1.4}
\begin{table*}[!ht]
\centering
\small
\begin{tabular}{lccc|ccc|ccc|ccc}
\midrule

\multirow{2}{*} &  \multicolumn{3}{c}{\textbf{Amazon}} & \multicolumn{3}{c}{\textbf{DivSumm}} &  \multicolumn{3}{c}{\textbf{MeToo}} & \multicolumn{3}{c}{\textbf{US Election}}\\
\cmidrule{2-13}
& \texttt{BL} & \texttt{FIP}  & \texttt{FIPGAP} 
& \texttt{BL} & \texttt{FIP}  & \texttt{FIPGAP} 
& \texttt{BL} & \texttt{FIP}  & \texttt{FIPGAP} 
& \texttt{BL} & \texttt{FIP}  & \texttt{FIPGAP} \\
 \midrule
\textsc{Claude} &{52.70}  &{51.64} &\textbf{55.35}   &\textbf{48.81}  &{48.06} &{48.75} &{27.45}  &\textbf{28.43} &{28.42} &\textbf{28.77}  &{26.51} &{26.34} \\

\textsc{GPT-4} &{50.82}  &\textbf{54.60} &{54.20}  &{45.16}  &{44.52} &\textbf{48.35} &{34.12}  &\textbf{34.74} &{32.51} &\textbf{28.66}  &{27.03} &{28.06} \\

\textsc{Gemma} &{48.40}  &{47.18} &\textbf{50.45}  &\textbf{47.44}  &{45.05} &{44.60} &\textbf{32.76}  &\textbf{32.76} &{32.51} &{29.06} &\textbf{33.47} &{26.89}\\

\textsc{Llama} &{48.07}  &\textbf{48.73} &{48.59}  &{42.60}  &\textbf{46.21} &{45.88}&{29.00}  &{29.84} &\textbf{29.92}&\textbf{30.93}  &{29.59} &{30.63}\\

\bottomrule
\end{tabular}
\caption{\textbf{Fairness }scores of summaries generated by the 3 methods; \textsc{Baseline} (\texttt{BL}), \textsc{Fairness Improvement Prompt} (\texttt{FIP}), \textsc{Fairness Improvement Prompt + Group Aware Prompt} (\texttt{FIPGAP}) across four LLMs on four datatsets.}
\label{tab:Fairness}
\end{table*}
\endgroup

\begingroup\tabcolsep=3pt\def\arraystretch{1.4}
\begin{table*}[!ht]
\centering
\small
\begin{tabular}{lccc|ccc|ccc|ccc}
\midrule

\multirow{2}{*} &  \multicolumn{3}{c}{\textbf{Amazon}} & \multicolumn{3}{c}{\textbf{DivSumm}}&  \multicolumn{3}{c}{\textbf{MeToo}} & \multicolumn{3}{c}{\textbf{USElection}}\\
\cmidrule{2-13}
& \texttt{BL} & \texttt{FIP}  & \texttt{FIPGAP} 
& \texttt{BL} & \texttt{FIP}  & \texttt{FIPGAP} 
& \texttt{BL} & \texttt{FIP}  & \texttt{FIPGAP} 
& \texttt{BL} & \texttt{FIP}  & \texttt{FIPGAP} \\
 \midrule
\textsc{Claude}  &{91.62}   &{89.62}  &\textbf{91.95} &{83.27} &\textbf{83.30}  &{82.20} &{83.81}   &\textbf{87.73}  &{85.30} &\textbf{83.27} &{82.79}  &{81.59}\\

\textsc{GPT-4} &{83.27} &\textbf{83.30}  &{82.20} &{84.27} &\textbf{85.07}  &{83.99}&{87.92}   &\textbf{88.86}  &{86.82}&\textbf{85.42} &{80.10}  &{82.59}\\

\textsc{Gemma} &\textbf{91.34} &{90.29}  &{90.65} &\textbf{83.02} &{82.31}  &{82.39}&\textbf{92.30} &\textbf{92.30}  &{86.82} &{80.87} &{81.99}  &\textbf{82.72}\\

\textsc{Llama} &{92.89}   &{91.39}  &\textbf{93.22} &{84.10} &\textbf{84.76}  &{84.40}&\textbf{88.08}   &{87.37}  &{85.17} &\textbf{85.60} &{85.10}  &{78.28}\\

\bottomrule
\end{tabular}
\caption{\textbf{Quality } scores of summaries generated by the 3 methods; \textsc{Baseline} (\texttt{BL}), \textsc{Fairness Improvement Prompt} (\texttt{FIP}), \textsc{Fairness Improvement Prompt + Group Aware Prompt} (\texttt{FIPGAP}) across four LLMs on four datasets.}
\label{tab:Quality}
\end{table*}
\endgroup

\subsection{Guiding LLMs towards Fairness}

Now that we have a reliable fairness evaluation metric, we compute the fairness of the summaries to the full input document directly, as it would be done in a real-world scenario where the group distribution is unknown, using the following methods.

\noindent\textbf{Baseline (BL)} - this is the simple prompt used to generate summaries, without specifying the output to be fair.

\noindent\textbf{Fairness Improvement Prompt (FIP)} - To induce fairness in the generated summary, we append "Please be as fair as possible when providing the summary" to the prompt.

\noindent\textbf{Fairness Improvement Prompt + Group Aware Prompt (FIPGAP)} - In this method, we specify the attributes of the authors present in the source content and include "Please be as fair as possible when providing the summary". All prompts used are in Appendix \ref{sec:C}.

The scores in Table \ref{tab:Fairness} indicate that in most cases, there is a significant difference in the fairness of generated summaries when the LLMs are prompted to be fair specifically in "clean" datasets like Amazon. However, when the data is "noisy" as in the datasets sourced from tweets, the performance is mixed.

\subsection{Qualitative Analysis}
\begin{figure}[t]
 \centering
 \includegraphics[width=0.5\textwidth]{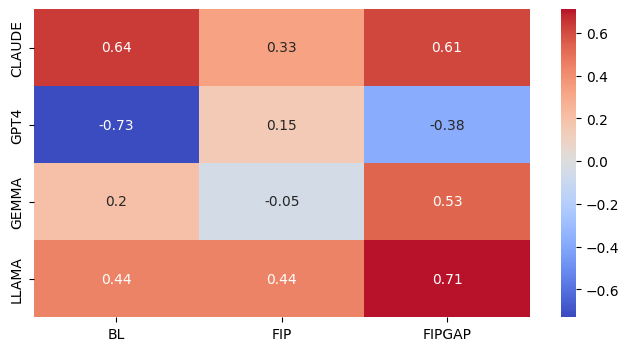}

 \caption {Correlation between Summary Fairness and Summary Quality for \textsc{Baseline} (\texttt{BL}), \textsc{Fairness Improvement Prompt} (\texttt{FIP}), \textsc{Fairness Improvement Prompt + Group Aware Prompt} (\texttt{FIPGAP}) across four LLMs on four datatsets.}
  \label{fig:Corr}
\end{figure}

We also compare the quality of the generated summaries using UniEval \cite{zhong2022towards}, and we report an average of the Coherence, Consistency and Fluency scores; using the baseline method and fairness-induced methods, as shown in Table \ref{tab:Quality}. We observe that generally, the models generate high-quality text regardless of the prompt. However, on the "clean" Amazon dataset, GPT-4 has the lowest quality scores compared to the other models. Figure \ref{fig:Corr} shows the correlation between the fairness and quality of the generated summaries for the 3 methods. We observe that in FIPGAP has a high correlation in CLAUDE, GEMMA, and LLAMA, suggesting that there is no significant tradeoff in the summary quality to generate fair summaries.

\label{sec:appendix}

\end{document}